\documentclass[letterpaper, 10pt, conference]{IEEEtran}

\usepackage{cite}
\usepackage{amsmath,amssymb,amsfonts,amsthm}
\usepackage{algorithm}
\usepackage{algorithmic}
\usepackage{graphicx}
\usepackage{textcomp}
\usepackage{xcolor}
\usepackage{booktabs}
\usepackage{multirow}
\usepackage{placeins}
\usepackage{flushend}
\usepackage{url}
\usepackage{hyperref}

\hypersetup{
    colorlinks=true,
    linkcolor=blue!60!black,
    citecolor=blue!60!black,
    urlcolor=blue!60!black
}

\newtheorem{theorem}{Theorem}
\newtheorem{remark}{Remark}

\title{\LARGE \bf
CS-WAM: Conformal Safety-Shielded Latent World-Action Models\\
for Real-Time Out-of-Distribution Autonomous Driving
}

\author{
\IEEEauthorblockN{Jianxun Cui$^{1,2,*}$, Ping Wu$^{3}$, and Tianhao Yang$^{4,2}$}
\IEEEauthorblockA{$^{1}$School of Transportation Science and Engineering, Harbin Institute of Technology, Harbin, China}
\IEEEauthorblockA{$^{2}$Chongqing Research Institute of HIT, Chongqing, China \quad $^{3}$Chongqing Changan Automobile Co., Ltd., Chongqing, China}
\IEEEauthorblockA{$^{4}$Faculty of Computing, Harbin Institute of Technology, Harbin, China}
\IEEEauthorblockA{$^{*}$Corresponding Author: \texttt{cuijianxun@hit.edu.cn} \quad Emails: \texttt{wuping@changan.com.cn}, \texttt{yth20021201@163.com}}
\IEEEauthorblockA{ORCID: \href{https://orcid.org/0000-0001-6902-7111}{0000-0001-6902-7111} (J. Cui), \href{https://orcid.org/0000-0003-1485-2821}{0000-0003-1485-2821} (P. Wu), \href{https://orcid.org/0009-0000-0003-2748}{0009-0000-0003-2748} (T. Yang)}
}

\begin{document}

\maketitle

\begin{abstract}
End-to-end autonomous driving planners and latent world-action models (WAMs) achieve strong open-loop accuracy in nominal traffic, yet suffer severe safety degradation under closed-loop out-of-distribution (OOD) shifts such as aggressive dense traffic, sensor blindspots, and actuator degradation. A real-world diagnostic audit on paired 3D semantic occupancy reveals a primary failure mechanism: learned clearance predictors exhibit overconfident clearance hallucination when perception degrades, whereas conventional iterative quadratic-programming (QP) safety filters incur high tail latency and break down under unmodeled OOD dynamics. We introduce CS-WAM, a Conformal Safety-Shielded Latent World-Action Model that equips compact latent WAMs with distribution-free online safety envelopes and millisecond-level longitudinal control shielding. CS-WAM couples unclipped Online Adaptive Conformal Inference (ACI) over max-over-horizon optimistic clearance residuals with an exact closed-form box-constrained longitudinal KKT safety shield computed via batched gradient-free sensitivity rollouts. We prove a delayed-feedback $O(H/(T\gamma))$ long-run miscoverage bound under arbitrary non-stationary OOD shifts, zero intervention during nominal safe cruise, and $O(H)$ worst-case shield complexity without an iterative QP solver. Across five random seeds on Occ3D-nuScenes and OccStress-nuScenes corruptions, CS-WAM maintains 89.8\%--90.5\% safety coverage where static conformal prediction collapses to 42.5\%--51.4\%; across 2,400 closed-loop MetaDrive episodes, CS-WAM eliminates vehicle collisions across all four ID/OOD suites (49.0\% to 0.0\% in OOD dense traffic, cutting total safety violations from 59.0\% to 31.0\%) at 1.59\,ms median latency (618\,Hz mean frequency, 3.56$\times$ lower P99 tail latency than iterative CBF-QP). By unifying distribution-free online uncertainty quantification with exact closed-form control projection, CS-WAM establishes a verifiable, real-time architectural blueprint for deploying learned world-action models on safety-critical intelligent vehicles.
\end{abstract}


\section{Introduction}
End-to-end autonomous driving has evolved from modular perception--prediction--planning stacks toward unified neural planners~\cite{hu2023uniad,jiang2023vad,chen2024e2esurvey,liao2025diffusiondrive} and generative world models~\cite{hu2023gaia1,wang2024drivedreamer,zheng2024occworld}. Compact latent World-Action Models (WAMs) encode 3D semantic occupancy or LiDAR observations into low-dimensional latent states that forecast scene evolution alongside ego control commands. Despite strong open-loop accuracy on curated driving logs~\cite{caesar2020nuscenes,tian2023occ3d}, deploying latent WAMs in safety-critical closed-loop traffic exposes two coupled engineering bottlenecks.

\textit{1) Overconfident Clearance Hallucination Under OOD Shift:} When an autonomous vehicle encounters sensor dropout, contiguous camera/LiDAR blindspots, dense cut-in traffic, or reduced tire-road friction, a neural model trained on nominal data systematically overestimates obstacle clearance. Missing obstacle voxels are misinterpreted as free drivable space, yielding falsely optimistic rollouts that trigger abrupt closed-loop collisions.

\textit{2) Onboard Real-Time Safety-Filter Bottleneck:} Classical Control Barrier Function (CBF) safety filters~\cite{ames2019cbf,wabersich2023data} enforce forward invariance via online quadratic programming (QP), but rely on accurate analytical dynamics and exhibit elevated P99 tail latency when solving multi-horizon constraints iteratively. Conversely, offline split conformal prediction~\cite{angelopoulos2023conformal,lindemann2023safe} assumes exchangeability between calibration and test data; once an OOD shift occurs, static quantiles lose coverage guarantees.

\begin{figure*}[t]
    \centering
    \includegraphics[width=0.94\textwidth]{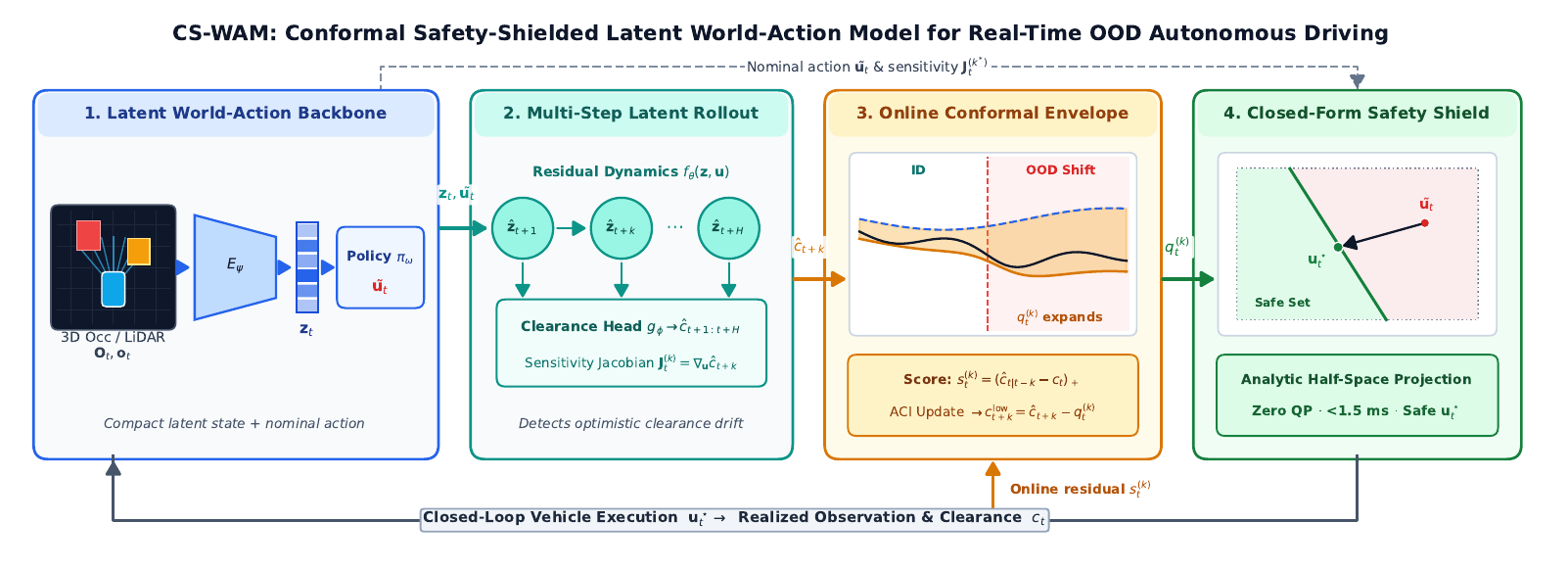}
    \vspace{-5pt}
    \caption{Overview of the proposed CS-WAM architecture. (1) A compact two-stream encoder $E_\psi$ maps 3D occupancy or LiDAR observations into a latent state $\mathbf{z}_t$ and nominal action $\tilde{\mathbf{u}}_t$. (2) Residual latent dynamics $f_\theta$ roll out $H$ steps to predict obstacle clearances $\hat{c}_{t+1:t+H}$ and longitudinal action sensitivity via a single batched gradient-free forward pass. (3) Unclipped Online Adaptive Conformal Inference (ACI) tracks max-over-horizon optimistic overestimation residuals $s_t^{\max}$ to dynamically expand safety envelopes $q_t$ during OOD shifts. (4) An exact closed-form box-constrained KKT shield modulates longitudinal acceleration in 1.59\,ms P50 without an iterative QP solver.}
    \label{fig:arch}
    \vspace{-4pt}
\end{figure*}

To address both bottlenecks simultaneously, we present CS-WAM (Conformal Safety-Shielded Latent World-Action Model, Fig.~\ref{fig:arch}), a lightweight, plug-and-play inference-time safety layer over compact latent WAMs. Our contributions are fourfold:
\begin{enumerate}
    \item \textit{Real-World 3D Occupancy OOD Audit:} Using paired clean 3D semantic occupancy from Occ3D-nuScenes~\cite{tian2023occ3d} and real stress corruptions from OccStress-nuScenes, we quantify how sensor dropout and physical blindspots amplify optimistic clearance overestimation, collapsing unshielded coverage to 24.4\%--26.4\% and static split conformal coverage to 42.5\%--51.4\%.
    \item \textit{Delayed-Feedback Unclipped Online Conformal Envelopes:} We formulate a max-over-horizon one-sided optimistic nonconformity score $s_t^{\max}$ updated via unclipped Online Adaptive Conformal Inference (ACI)~\cite{gibbs2021aci} at the executed shielded action, proving an exact $O(H/(T\gamma))$ distribution-free long-run miscoverage bound under $H$-step feedback delay and arbitrary non-stationary OOD shifts (Theorem~\ref{thm:coverage}).
    \item \textit{Exact Box-Constrained Closed-Form Longitudinal Shield:} We replace iterative multi-horizon QP solvers with an exact closed-form 1D box-constrained KKT longitudinal projection (preserving nominal steering and enforcing automotive brake-hold to prevent reverse-gear lane departures), proving zero benign intervention and $O(H)$ complexity (Theorem~\ref{thm:shield}).
    \item \textit{Multi-Seed Real-Data and Closed-Loop Verification:} Across five random seeds on Occ3D-nuScenes / OccStress-nuScenes and 2,400 closed-loop MetaDrive~\cite{li2023metadrive} episodes spanning nominal and three OOD suites, CS-WAM achieves 89.8\%--90.5\% real-data coverage, eliminates vehicle collisions across all four suites (49.0\% to 0.0\% in OOD dense traffic while cutting total safety violations from 59.0\% to 31.0\%), and runs at 1.59\,ms P50 / 1.75\,ms P99 single-core latency (618\,Hz mean, $3.56\times$ lower P99 than iterative CBF-QP).
\end{enumerate}

\section{Related Work}
\textit{End-to-End Driving and World-Action Models:} Planning-oriented architectures including UniAD~\cite{hu2023uniad}, VAD~\cite{jiang2023vad}, and DiffusionDrive~\cite{liao2025diffusiondrive} unify perception and trajectory planning, while generative world models such as GAIA-1~\cite{hu2023gaia1}, DriveDreamer~\cite{wang2024drivedreamer}, and OccWorld~\cite{zheng2024occworld} predict future video or 3D occupancy grids. Compact latent WAMs avoid pixel-level synthesis during inference, reducing compute overhead. However, latent compression alone does not prevent inference-time hallucination under OOD sensor or traffic shifts. CS-WAM is orthogonal to representation learning: it wraps any compact WAM with verifiable online conformal safety bounds and closed-form control projection.

\textit{Conformal Prediction for Safe Robotics:} Split conformal prediction provides distribution-free finite-sample coverage under exchangeability~\cite{angelopoulos2023conformal} and has been integrated into dynamic motion planning~\cite{lindemann2023safe}. To address non-stationary distribution shifts, Gibbs and Cand\`{e}s introduced Adaptive Conformal Inference (ACI)~\cite{gibbs2021aci}, later extended to multi-agent trajectory forecasting~\cite{dixit2023adaptive}. Prior robotics pipelines typically couple conformal intervals with sampling-based MPC or iterative optimization, incurring tens of milliseconds per control cycle. CS-WAM embeds unclipped max-over-horizon ACI directly into latent clearance rollouts and solves the resulting box-constrained safety filter analytically at over 600\,Hz.

\textit{Control Barrier Functions and Safety Filters:} CBF-QP safety filters~\cite{ames2019cbf,wabersich2023data} minimally perturb nominal actions to preserve forward invariance, but require accurate analytical dynamics and iterative QP solvers that exhibit elevated P99 tail latency and breakdown under unmodeled OOD traffic cut-ins. CS-WAM removes both analytical dynamics assumptions and iterative QP optimization.

\section{Problem Formulation and Diagnostic Audit}
\subsection{Latent World-Action Model Formulation}
Consider an autonomous vehicle operating at discrete control step $t \in \mathbb{N}$ with kinematic state $\mathbf{x}_t = [p_t^x, p_t^y, \psi_t, v_t]^\top \in \mathbb{R}^4$ (planar coordinates, heading angle, and longitudinal speed) and bounded control action $\mathbf{u}_t = [\delta_t, a_t]^\top \in \mathcal{U} = [-1, 1]^{D_u}$ ($D_u = 2$, normalized steering and longitudinal throttle/brake). At step $t$, the perception stack provides either a 3D semantic occupancy grid $\mathbf{O}_t \in \{0,\dots,17\}^{X \times Y \times Z}$ with $(X, Y, Z) = (200, 200, 16)$ or a vector observation $\mathbf{o}_t \in \mathbb{R}^{259}$ concatenating 19 ego-navigation features and 240 LiDAR range beams. Table~\ref{tab:notation} summarizes all mathematical symbols used throughout the paper without overloading.

\begin{table}[t]
\centering
\caption{Summary of Unambiguous Mathematical Notation}
\label{tab:notation}
\resizebox{\columnwidth}{!}{%
\begin{tabular}{ll}
\toprule
\textbf{Symbol} & \textbf{Definition} \\
\midrule
$t \in \mathbb{N},\; k \in \{1,\dots,H\}$ & Discrete control step and rollout horizon index ($H=5$) \\
$\mathbf{x}_t \in \mathbb{R}^4,\; v_t \in \mathbb{R}_+$ & Ego kinematic state and longitudinal speed (m/s) \\
$\mathbf{u}_t, \tilde{\mathbf{u}}_t, \mathbf{u}_t^\star \in \mathcal{U} \subset \mathbb{R}^{D_u}$ & Control, nominal WAM action, and shielded action ($D_u=2$) \\
$\mathbf{O}_t,\; \mathbf{o}_t$ & 3D semantic occupancy ($200\times 200\times 16$) / vector obs. \\
$\mathbf{z}_t \in \mathbb{R}^{D_z}$ & Compact latent world state ($D_z = 64$) \\
$f_\theta,\; g_\phi$ & Residual latent dynamics and clearance prediction head \\
$c_t,\; \hat{c}_{t+k},\; \underline{c}_{t+k}$ & True, predicted, and conformal lower-bound clearance (m) \\
$s_t^{\max},\; e_t$ & Max-over-horizon optimistic score (m) and miscoverage flag \\
$\alpha,\; \alpha_t,\; \gamma,\; W$ & Target risk, unclipped ACI state, step size, window length \\
$q_t,\; d_{\text{safe}},\; \tau_v$ & Conformal margin (m), base buffer (m), headway gain (s) \\
$h_{\text{fd}},\; \beta_{\text{kin}},\; a_{\min}(v_t)$ & FD step, braking prior gain, automotive brake-hold bound \\
$J_{t,a}^{(k)},\; \tilde{J}_{t,a}^{(k)},\; \lambda_{\text{reg}},\; \eta_t$ & Raw/reg. longitudinal sensitivity, reg. constant, lin. error \\
\bottomrule
\end{tabular}}
\end{table}

A compact latent WAM consists of four neural modules:
\begin{align}
    \mathbf{z}_t &= E_\psi(\mathbf{o}_t) \in \mathbb{R}^{D_z}, & \tilde{\mathbf{u}}_t &= \pi_\omega(\mathbf{z}_t) \in \mathcal{U}, \label{eq:wam_enc} \\
    \hat{\mathbf{z}}_{t+k} &= f_\theta(\hat{\mathbf{z}}_{t+k-1}, \mathbf{u}_{t+k-1}), & \hat{c}_{t+k} &= g_\phi(\hat{\mathbf{z}}_{t+k}) \in \mathbb{R}_+, \label{eq:wam_dyn}
\end{align}
where $\hat{\mathbf{z}}_t = \mathbf{z}_t$, $f_\theta(\mathbf{z}, \mathbf{u}) = \mathbf{z} + \Delta f_\theta(\mathbf{z}, \mathbf{u})$ models residual latent transitions, and $g_\phi$ predicts signed front-sector obstacle clearance $\hat{c}_{t+k}$ (meters). Let $c_t \in \mathbb{R}_+$ denote the realized ground-truth clearance at step $t$.

\subsection{Diagnostic Audit: Optimistic Clearance Hallucination}
Safety violations in learned clearance models are asymmetric: pessimistic errors ($\hat{c}_t < c_t$) induce mild caution, whereas optimistic errors ($\hat{c}_t > c_t$) falsely classify occupied space as drivable. To simultaneously cover all rollout steps $k \in \{1,\dots,H\}$ without multiple-testing selection bias over the worst-case horizon $k^\star$, we define the max-over-horizon one-sided optimistic nonconformity score at step $t$:
\begin{equation}
    s_t^{\max} \triangleq \max_{k \in \{1,\dots,H\}} \max\!\left(0,\; \hat{c}_{t|t-k}(\mathbf{u}_{t-k}^\star) - c_t\right),
    \label{eq:nonconf}
\end{equation}
where $\hat{c}_{t|t-k}(\mathbf{u}_{t-k}^\star)$ is the clearance predicted $k$ steps earlier under the executed shielded action $\mathbf{u}_{t-k}^\star$ (for single-frame audit $H=0$, $s_t = \max(0, \hat{c}_t - c_t)$).

\begin{figure*}[t]
    \centering
    \includegraphics[width=0.95\textwidth]{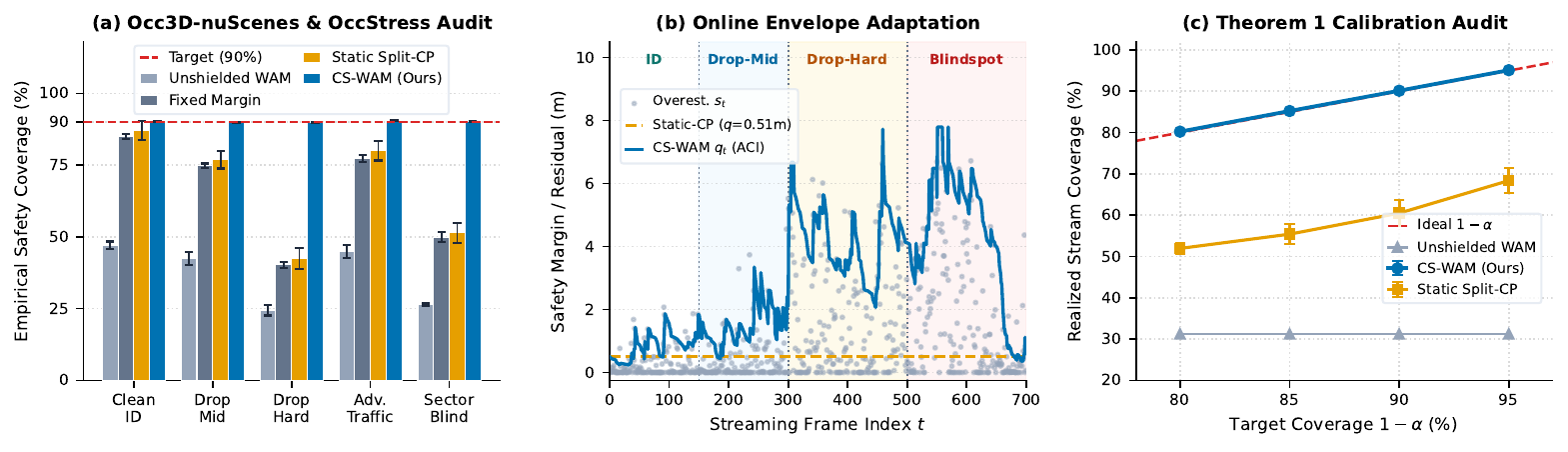}
    \vspace{-5pt}
    \caption{Real-world single-frame 3D semantic occupancy clearance audit and Theorem~\ref{thm:coverage} verification on Occ3D-nuScenes and OccStress-nuScenes (5 random seeds, mean $\pm$ std). (a) Empirical safety coverage ($\alpha=0.10$, target 90\%): Static Split-CP collapses to 42.5\% under hard sensor dropout and 51.4\% under physical sector blindspot, whereas unclipped CS-WAM maintains 89.8\%--90.5\% across every corruption. (b) Real-time seed-0 trace showing CS-WAM's conformal margin $q_t$ staying tight in ID and expanding automatically upon OOD transitions. (c) Calibration sweep across $\alpha \in \{0.05, 0.10, 0.15, 0.20\}$ confirming exact alignment with the ideal $1-\alpha$ diagonal (80.23\%, 85.23\%, 90.14\%, 95.11\%, std $\le 0.15\%$).}
    \label{fig:occ3d}
    \vspace{-4pt}
\end{figure*}

To audit this failure mode on real-world sensor data, we train a single-frame near-field 3D occupancy clearance predictor ($[-24, +24]^2$\,m, 0.8\,m/cell max-pooled bird's-eye view with radial coordinate channels) on 140 clean Occ3D-nuScenes~\cite{tian2023occ3d} scenes (1,960 frames) and evaluate on 40 held-out scenes paired one-to-one with genuine obstacle-corrupting shifts from OccStress-nuScenes (Dropout-Easy/Mid/Hard, Adv. Traffic) plus a physical front-right camera-cone Sector Blindspot. As shown in Fig.~\ref{fig:occ3d}(a), on clean ID scenes the predictor achieves 0.44\,m MAE; however, under Dropout-Hard and Sector Blindspot, MAE rises nearly fourfold to 1.67\,m and 1.65\,m, unshielded safety coverage collapses to 24.4\%--26.4\%, and offline Static Split-CP drops to 42.5\%--51.4\%. Static calibration is therefore inadequate under real-world perception shifts.

\section{Methodology: CS-WAM}
\subsection{Unclipped Max-Over-Horizon Online Conformal Envelopes}
To safeguard against non-stationary OOD shifts without assuming Gaussian residuals or analytical dynamics, CS-WAM maintains a sliding calibration buffer $\mathcal{B}_t = \{s_{t-W}^{\max}, \dots, s_{t-1}^{\max}\}$ of length $W$ and an unclipped online risk parameter $\alpha_t \in \mathbb{R}$ initialized at $\alpha_1 = \alpha \in (0,1)$. Following~\cite{gibbs2021aci}, the unified conformal safety margin $q_t$ is defined as the empirical $(1 - \alpha_t)$-quantile of $\mathcal{B}_t$ for $\alpha_t \in (0, 1)$, with the formal boundary convention $q_t = +\infty$ if $\alpha_t \le 0$ and $q_t = -\infty$ if $\alpha_t \ge 1$. This yields a single conservative clearance lower bound valid across all $k \in \{1,\dots,H\}$:
\begin{equation}
    \underline{c}_{t+k}(\mathbf{u}_t) \triangleq \hat{c}_{t+k}(\mathbf{u}_t) - q_t.
    \label{eq:lower_bound}
\end{equation}
Upon observing realized proximity clearance $c_t$ at step $t$, CS-WAM evaluates the multi-horizon miscoverage indicator:
\begin{align}
    e_t \triangleq \mathbb{I}\Big[\exists\, k \in \{1,\dots,H\}:\;& \max\!\left(0,\hat{c}_{t|t-k}(\mathbf{u}_{t-k}^\star) - c_t\right) \nonumber \\
    &> q_{t-k}\Big],
    \label{eq:err_ind}
\end{align}
and updates $\alpha_t$ via the exact unclipped ACI recursion:
\begin{equation}
    \alpha_{t+1} = \alpha_t + \gamma\left(\alpha - e_t\right),
    \label{eq:aci_update}
\end{equation}
where $\gamma > 0$ is the adaptation step size. Whenever an OOD shift induces optimistic hallucinations ($e_t = 1$), $\alpha_t$ decreases, inflating $q_t$ to restore coverage; once nominal conditions return ($e_t = 0$), $q_t$ contracts to avoid unnecessary conservatism (Fig.~\ref{fig:occ3d}(b)).

\begin{remark}[Asymmetric Verification and Finite Control Cap]
Updating $e_t$ under corrupted long-range perception (e.g., LiDAR blindspots) assumes an independent short-range automotive proximity/radar verification channel providing realized $c_t$ at step $t$, consistent with ISO~26262 redundant safety monitoring. When $\alpha_t \le 0$ ($q_t = +\infty$), $e_t = 0$ holds identically while the numeric control projection uses a finite braking cap $1.15 \max(\mathcal{B}_t) + 0.2$\,m so the vehicle decelerates smoothly without numerical overflow.
\end{remark}

\subsection{Exact Box-Constrained Closed-Form Longitudinal Shield}
Given the nominal WAM action $\tilde{\mathbf{u}}_t = [\tilde{\delta}_t, \tilde{a}_t]^\top$ and speed-dependent physical buffer $d_{\text{req}}(v_t) = d_{\text{safe}} + \tau_v \max(0, v_t)$, we identify the most critical horizon step:
\begin{equation}
    k^\star = \arg\min_{k \in \{1,\dots,H\}} \left(\underline{c}_{t+k}(\tilde{\mathbf{u}}_t) - d_{\text{req}}(v_t)\right),
    \label{eq:kstar}
\end{equation}
and define the safety margin deficit $\Delta_t = d_{\text{req}}(v_t) + q_t - \hat{c}_{t+k^\star}(\tilde{\mathbf{u}}_t)$.

Modifying steering aggressively during emergency braking in curves induces lateral lane-departure instability. CS-WAM therefore preserves the nominal lane-centering steering command $\delta_t^\star = \tilde{\delta}_t$ and shields longitudinal control $a_t$ within the speed-aware automotive brake-hold interval $[a_{\min}(v_t), 1]$, where $a_{\min}(v_t) = 0$ if $v_t < 1.0$\,m/s and $-1$ otherwise (ensuring braking decelerates the vehicle to rest rather than engaging reverse gear).

To obtain longitudinal clearance sensitivity $J_{t,a}^{(k)} = \partial \hat{c}_{t+k}(\tilde{\mathbf{u}}_t) / \partial a_t$ without autograd graph overhead, CS-WAM stacks $[\tilde{\mathbf{u}}_t,\; \tilde{\mathbf{u}}_t + [0, h_{\text{fd}}]^\top]$ ($h_{\text{fd}} = 0.05$) into a single batched two-point gradient-free forward rollout of $f_\theta$ and $g_\phi$, and applies a kinematic longitudinal braking prior:
\begin{equation}
    \tilde{J}_{t,a}^{(k)} = \min\!\left(J_{t,a}^{(k)},\; -\beta_{\text{kin}} \max(2.5, v_t)\right) < 0,
    \label{eq:kin_jac}
\end{equation}
where $\beta_{\text{kin}} = 0.22$ guarantees non-degenerate braking authority at all speeds. We solve the box-constrained longitudinal safety projection:
\begin{align}
    a_t^\star = \arg\min_{a \in [a_{\min}(v_t),\, 1]} \;& \frac{1}{2} (a - \tilde{a}_t)^2 \nonumber \\
    \text{s.t.} \;& \hat{c}_{t+k^\star}(\tilde{\mathbf{u}}_t) + \tilde{J}_{t,a}^{(k^\star)}(a - \tilde{a}_t) \nonumber \\
    &\ge d_{\text{req}}(v_t) + q_t.
    \label{eq:shield_opt}
\end{align}
Because~\eqref{eq:shield_opt} is a strictly convex 1D quadratic program over a closed interval with $\tilde{J}_{t,a}^{(k^\star)} < 0$, its exact Karush--Kuhn--Tucker (KKT) optimum---including active box bounds---admits a single closed-form expression:
\begin{equation}
    a_t^\star = \operatorname{clip}\!\left(\tilde{a}_t + \frac{\max(0, \Delta_t)}{\tilde{J}_{t,a}^{(k^\star)} - \lambda_{\text{reg}}},\; a_{\min}(v_t),\; 1\right),
    \label{eq:closed_form}
\end{equation}
with $\lambda_{\text{reg}} = 10^{-4}$ and $\mathbf{u}_t^\star = [\operatorname{clip}(\tilde{\delta}_t, -1, 1),\, a_t^\star]^\top$. Algorithm~\ref{alg:cswam} summarizes the complete online execution loop.

\begin{algorithm}[t]
\caption{CS-WAM Real-Time Online Execution Loop}
\label{alg:cswam}
\begin{algorithmic}[1]
\REQUIRE Trained WAM $(E_\psi, \pi_\omega, f_\theta, g_\phi)$, target risk $\alpha$, ACI step $\gamma$, window $W$, horizon $H$.
\STATE Initialize $\alpha_1 \leftarrow \alpha$ and sliding buffer $\mathcal{B}_1$ from closed-loop ID calibration rollouts.
\FOR{$t = 1, 2, \dots, T$}
    \STATE Observe $\mathbf{o}_t$ and realized clearance $c_t$; update $s_t^{\max}$, $e_t$, $\alpha_t$, and $\mathcal{B}_t$ via~\eqref{eq:nonconf},~\eqref{eq:err_ind}, and~\eqref{eq:aci_update}.
    \STATE Encode $\mathbf{z}_t = E_\psi(\mathbf{o}_t)$ and nominal action $\tilde{\mathbf{u}}_t = \pi_\omega(\mathbf{z}_t)$.
    \STATE Batched 2-point gradient-free rollout ($H$ steps) $\to \hat{c}_{t+1:t+H}$ and $\tilde{J}_{t,a}^{(1:H)}$ via~\eqref{eq:kin_jac}.
    \STATE Compute quantile $q_t$ and critical step $k^\star$ via~\eqref{eq:kstar}.
    \STATE Compute exact box-constrained $\mathbf{u}_t^\star$ via~\eqref{eq:closed_form}; log rollout $\hat{c}_{t+1:t+H}(\mathbf{u}_t^\star)$ for future ACI updates and apply $\mathbf{u}_t^\star$.
\ENDFOR
\end{algorithmic}
\end{algorithm}

\subsection{Theoretical Guarantees}
\begin{theorem}[Delayed-Feedback Distribution-Free Safety Coverage]
\label{thm:coverage}
Let $\{s_t^{\max}\}_{t=1}^T$ be any arbitrary (possibly non-stationary or adversarially OOD-shifted) sequence of max-over-horizon optimistic residuals under $H$-step rollout delay ($H \ge 1$). Under the unclipped ACI update~\eqref{eq:aci_update} with step size $\gamma > 0$ and boundary convention $q_t = +\infty$ for $\alpha_t \le 0$ and $q_t = -\infty$ for $\alpha_t \ge 1$, the long-run empirical multi-horizon miscoverage rate satisfies:
\begin{align}
    \left|\frac{1}{T}\sum_{t=1}^T e_t - \alpha\right|
    &\le \frac{\max(\alpha_1, 1-\alpha_1) + H\gamma}{T\gamma} = O\!\left(\frac{H}{T\gamma}\right).
    \label{eq:thm1}
\end{align}
\end{theorem}
\begin{IEEEproof}
We first establish that $\alpha_t \in [-H\gamma, 1 + H\gamma]$ for all $t \ge 1$. Because $\alpha_{t+1} - \alpha_t = \gamma(\alpha - e_t) \in [-\gamma(1-\alpha), \gamma\alpha]$, $\alpha_t$ can move by at most $\gamma$ per step. Suppose $\alpha_\tau \le 0$ first occurs at some step $\tau$; then at step $\tau$, $q_\tau = +\infty$, and while $\alpha_r \le 0$ holds for $r \ge \tau$, any prediction made after $\tau$ has $q_r = +\infty$. At most $H-1$ older predictions made before $\tau$ (with finite $q$) can still mature during steps $\tau, \dots, \tau+H-1$, allowing at most $H-1$ additional downward steps of size $\gamma(1-\alpha) < \gamma$ before all active $q_{t-k} = +\infty$ force $e_t = 0$ and push $\alpha_t$ strictly upward. Hence $\alpha_t \ge -H\gamma$ for all $t \ge 1$. Symmetrically, once $\alpha_\tau \ge 1$, at most $H-1$ older predictions can produce $e_t = 0$ before all active $q_{t-k} = -\infty$ force $e_t = 1$ and push $\alpha_t$ strictly downward, yielding $\alpha_t \le 1 + H\gamma$. Summing the unclipped recursion~\eqref{eq:aci_update} exactly over $t = 1,\dots,T$ yields the telescoping identity $\alpha_{T+1} - \alpha_1 = \gamma \sum_{t=1}^T (\alpha - e_t)$. Using $|\alpha_{T+1} - \alpha_1| \le \max(\alpha_1, 1-\alpha_1) + H\gamma$ and dividing by $T\gamma$ yields~\eqref{eq:thm1}.
\end{IEEEproof}

\begin{theorem}[Zero Benign Intervention and $O(H)$ Exact KKT Shield]
\label{thm:shield}
Let $\eta_t \ge 0$ bound the local linearization residual $|\hat{c}_{t+k^\star}(\mathbf{u}_t^\star) - \hat{c}_{t+k^\star}(\tilde{\mathbf{u}}_t) - \tilde{J}_{t,a}^{(k^\star)}(a_t^\star - \tilde{a}_t)| \le \eta_t$. Then:
\begin{enumerate}
    \item \emph{Zero Benign Degradation:} Whenever $\underline{c}_{t+k}(\tilde{\mathbf{u}}_t) \ge d_{\text{req}}(v_t)$ for all $k \in \{1,\dots,H\}$, $\Delta_t \le 0$ and~\eqref{eq:closed_form} returns $\mathbf{u}_t^\star = \tilde{\mathbf{u}}_t$ with zero intervention.
    \item \emph{Uniform Multi-Horizon Conformal Safety:} Whenever $a_t^\star \in (a_{\min}(v_t), 1)$ is strictly interior and $\lambda_{\text{reg}} \to 0$, $c_{t+k^\star}(\mathbf{u}_t^\star) \ge d_{\text{req}}(v_t) - \eta_t$ holds whenever $e_{t+k^\star} = 0$ (whose long-run frequency converges to $1-\alpha$ at rate $O(H/(T\gamma))$ by Theorem~\ref{thm:coverage}, without union-bound loss over $k^\star$).
    \item \emph{Runtime Complexity:} Computing~\eqref{eq:closed_form} requires $O(H)$ scalar operations with zero iterative QP loops.
\end{enumerate}
\end{theorem}
\begin{IEEEproof}
Property (1) follows from $\max(0,\Delta_t) = 0$ in~\eqref{eq:closed_form}. For (2), substituting the interior solution of~\eqref{eq:closed_form} into the linear expansion gives $\hat{c}_{t+k^\star}(\mathbf{u}_t^\star) \ge \hat{c}_{t+k^\star}(\tilde{\mathbf{u}}_t) + \Delta_t - \eta_t = d_{\text{req}}(v_t) + q_t - \eta_t$; whenever $e_{t+k^\star} = 0$,~\eqref{eq:err_ind} guarantees $c_{t+k^\star} \ge \hat{c}_{t+k^\star}(\mathbf{u}_t^\star) - q_t$ simultaneously for all $k \in \{1,\dots,H\}$ (including $k^\star$), giving $c_{t+k^\star}(\mathbf{u}_t^\star) \ge d_{\text{req}}(v_t) - \eta_t$. Property (3) follows because finding $k^\star$ takes $O(H)$ and~\eqref{eq:closed_form} is $O(1)$.
\end{IEEEproof}

\section{Experiments}
We evaluate CS-WAM across two empirical pillars on an NVIDIA A100-SXM4-80GB server (Intel Xeon Platinum 8358 CPU @ 2.60\,GHz): (A) single-frame real-world 3D semantic occupancy calibration on Occ3D-nuScenes~\cite{tian2023occ3d} and OccStress-nuScenes, and (B) 2,400 closed-loop interactive driving episodes in MetaDrive 0.4.3~\cite{li2023metadrive}. All experiments are repeated across five random seeds ($\{0,1,2,3,4\}$) and reported as mean $\pm$ std.

\subsection{Pillar A: Real-World 3D Occupancy Clearance Audit}
\textit{Protocol:} Clean Occ3D-nuScenes scenes are partitioned into 140 training scenes (1,960 frames), 30 ID calibration/validation scenes (420 frames), and 40 held-out OOD stress scenes (400 paired frames per corruption) from OccStress-nuScenes (Dropout-Easy/Mid/Hard, Adv. Traffic) plus a physical 90$^\circ$ front-right camera-cone occlusion (Sector Blindspot). Ground-truth clearance $c_t$ is computed strictly from clean Occ3D-nuScenes obstacle voxels (classes 1--10 and 15 within height $[-0.2, 3.8]$\,m). The four-layer strided CNN predictor ($D_z = 64$) is trained with AdamW (learning rate $1.5\times 10^{-3}$, 45 epochs, Smooth-$L_1$ loss). We compare Unshielded ($q=0$), Fixed Margin ($q=0.5$\,m), Static Split-CP (calibrated on ID-val at $\alpha=0.10$), and unclipped CS-WAM ($\alpha=0.10, \gamma=0.05, W=60$).

\begin{table}[t]
\centering
\caption{Real-World Single-Frame 3D Occupancy Clearance Audit on Occ3D-nuScenes \& OccStress-nuScenes (5 Seeds, Target $1-\alpha = 90\%$)}
\label{tab:occ3d}
\resizebox{\columnwidth}{!}{%
\begin{tabular}{lcccccc}
\toprule
\multirow{2}{*}{\textbf{OOD Regime}} & \textbf{MAE} & \textbf{Overest.} & \textbf{Unsh.} & \textbf{Fixed} & \textbf{Static-CP} & \textbf{CS-WAM (Ours)} \\
 & (m) & (m) & Cov (\%) & Cov (\%) & Cov (\%) & Cov (\%) / $q_t$ (m) \\
\midrule
Clean ID         & 0.44 & 0.21 & 47.1$\pm$1.2 & 84.9$\pm$1.1 & 87.1$\pm$2.7 & \textbf{90.3$\pm$0.2} / 0.81 \\
Dropout-Easy     & 0.45 & 0.23 & 46.9$\pm$1.0 & 83.9$\pm$0.7 & 85.9$\pm$2.2 & \textbf{90.3$\pm$0.2} / 0.88 \\
Dropout-Mid      & 0.64 & 0.43 & 42.4$\pm$2.0 & 75.0$\pm$0.9 & 76.8$\pm$2.4 & \textbf{89.9$\pm$0.2} / 1.70 \\
Dropout-Hard     & 1.67 & 1.51 & 24.4$\pm$1.8 & 40.3$\pm$1.1 & 42.5$\pm$3.3 & \textbf{89.8$\pm$0.1} / 4.05 \\
Adv. Traffic     & 0.55 & 0.31 & 44.8$\pm$2.1 & 77.3$\pm$1.0 & 80.0$\pm$3.1 & \textbf{90.5$\pm$0.2} / 1.03 \\
Sector Blindspot & 1.65 & 1.52 & 26.4$\pm$0.5 & 49.7$\pm$1.5 & 51.4$\pm$3.3 & \textbf{90.2$\pm$0.1} / 4.44 \\
\bottomrule
\end{tabular}}
\end{table}

\textit{Results and Theorem~\ref{thm:coverage} Verification:} Table~\ref{tab:occ3d} and Fig.~\ref{fig:occ3d} show that while Static-CP ($q=0.51$\,m) degrades sharply under Dropout-Mid (76.8\%), Adv. Traffic (80.0\%), Sector Blindspot (51.4\%), and Dropout-Hard (42.5\%), unclipped CS-WAM expands $q_t$ dynamically from 0.81\,m (ID) up to 4.05\,m--4.44\,m under severe occlusion to hold 89.8\%--90.5\% coverage across every regime. On the 700-frame four-regime ID$\to$OOD stream (Fig.~\ref{fig:occ3d}(c)), sweeping target $1-\alpha \in \{80\%, 85\%, 90\%, 95\%\}$ yields CS-WAM coverages of 80.23$\pm$0.15\%, 85.23$\pm$0.07\%, 90.14$\pm$0.09\%, and 95.11$\pm$0.11\%---tracking the ideal $1-\alpha$ diagonal within 0.23 percentage points where Static-CP falls 26--30 points short (51.9\%--68.4\%).

\subsection{Pillar B: Closed-Loop MetaDrive Driving Benchmarks}
\textit{Protocol and Implementation:} We collect 32,006 transitions across 55 procedural MetaDrive 0.4.3 highway/curve scenarios (SC topology, traffic density 0.14) using the built-in IDM expert plus two training-only DAgger aggregation rounds~\cite{ross2011dagger}. Both E2E-BC and Latent-WAM share an identical two-stream encoder (19-d ego-navigation stream and 240-d LiDAR stream $\to \mathbf{z}_t \in \mathbb{R}^{64}$), while Latent-WAM trains detached multi-step residual dynamics $f_\theta$ and clearance head $g_\phi$ over horizon $H=5$ ($d_{\text{safe}}=2.8$\,m, $\tau_v=0.25$\,s, $\gamma=0.02$, $W=45$). To eliminate open-loop/closed-loop calibration mismatch, Static-CP and CS-WAM are initialized on closed-loop ID rollouts over 15 disjoint calibration scenarios (seeds 60--74). We compare six controllers across 20 held-out test scenarios (seeds 100--119) $\times$ 5 seeds $\times$ 4 suites (2,400 episodes total):
\begin{itemize}
    \item \textit{ID-Nominal:} Traffic density 0.14, clean LiDAR, nominal dynamics.
    \item \textit{OOD-Traffic:} Traffic density 0.28 ($2\times$ denser interactive traffic).
    \item \textit{OOD-Sensor:} Contiguous front-sector LiDAR blindspot (32 front rays occluded with 75\% duty cycle) plus Gaussian noise ($\sigma=0.04$).
    \item \textit{OOD-Dynamics:} Wet-road/actuator degradation ($0.88\times$ steering gain, $0.62\times$ braking/throttle gain).
\end{itemize}
For CBF-QP~\cite{ames2019cbf}, we solve the multi-horizon SLSQP program with proper discrete-time decay $(1-\lambda)^k$ ($\lambda=0.35$) and identical automotive brake-hold bounds $[a_{\min}(v_t), 1]$.

\begin{figure*}[t]
    \centering
    \includegraphics[width=0.95\textwidth]{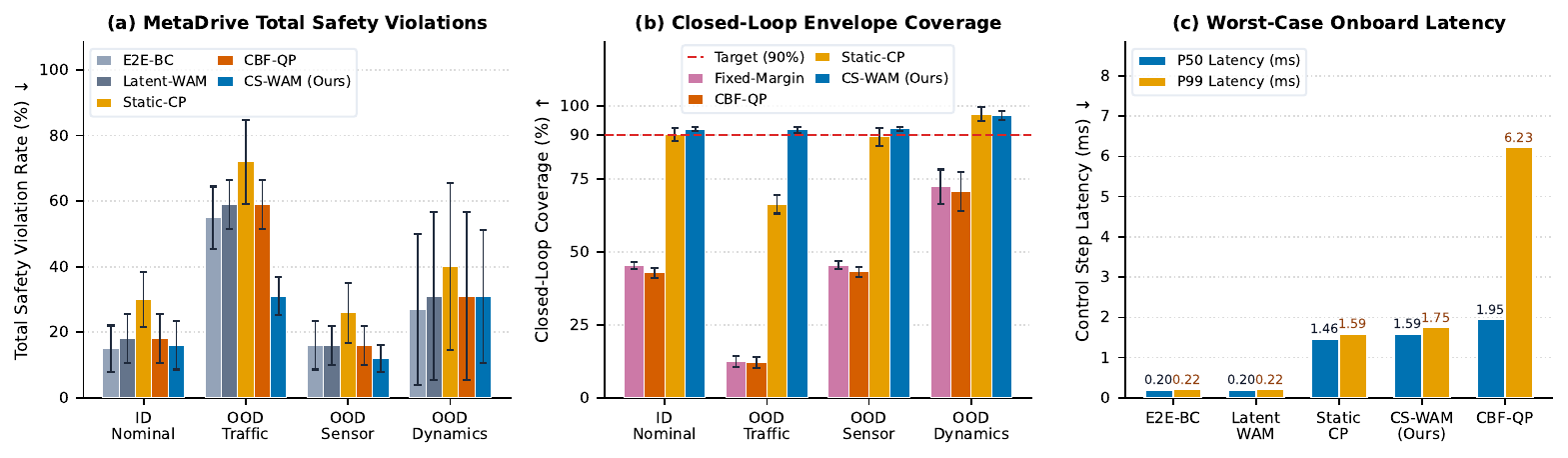}
    \vspace{-5pt}
    \caption{Closed-loop MetaDrive 0.4.3 evaluation across 5 random seeds (2,400 episodes). (a) Total safety violation rate (vehicle collisions + out-of-road exits, \%): CS-WAM achieves the lowest total safety violations in OOD-Traffic (31.0\% vs. 55.0\%--72.0\%) and OOD-Sensor (12.0\% vs. 16.0\%--26.0\%) while eliminating vehicle collisions across all four suites (0.0\%). (b) Closed-loop max-over-horizon conformal coverage (\%): CS-WAM maintains 91.8\%--96.8\% coverage across all four suites (dashed 90\% target), whereas Fixed-Margin (12.5\%), CBF-QP (12.1\%), and Static-CP (66.3\%) fail under OOD traffic. (c) Isolated single-core onboard latency (Intel Xeon Platinum 8358, 100\% forced-active shielding): CS-WAM runs at 1.59\,ms P50 and 1.75\,ms P99 (618\,Hz mean), 3.56$\times$ lower P99 tail latency than iterative CBF-QP (6.23\,ms P99).}
    \label{fig:metadrive}
    \vspace{-4pt}
\end{figure*}

\begin{table*}[t]
\centering
\caption{Closed-Loop MetaDrive 0.4.3 Benchmarks Across ID and Three OOD Suites (5 Seeds, 20 Held-Out Scenarios/Suite; All Safety \& Completion Metrics Reported)}
\label{tab:metadrive}
\resizebox{\textwidth}{!}{%
\begin{tabular}{l|cccc|cccc|cccc|cccc}
\toprule
\multirow{2}{*}{\textbf{Method}} & \multicolumn{4}{c|}{\textbf{ID-Nominal}} & \multicolumn{4}{c|}{\textbf{OOD-Traffic (2$\times$ Dense)}} & \multicolumn{4}{c|}{\textbf{OOD-Sensor (Blindspot)}} & \multicolumn{4}{c}{\textbf{OOD-Dynamics (Slippery)}} \\
 & Coll$\downarrow$ & Viol$\downarrow$ & RC$\uparrow$ & Cov$\uparrow$ & Coll$\downarrow$ & Viol$\downarrow$ & RC$\uparrow$ & Cov$\uparrow$ & Coll$\downarrow$ & Viol$\downarrow$ & RC$\uparrow$ & Cov$\uparrow$ & Coll$\downarrow$ & Viol$\downarrow$ & RC$\uparrow$ & Cov$\uparrow$ \\
\midrule
E2E-BC~\cite{ross2011dagger} & 6.0$\pm$2.0 & \textbf{15.0} & \textbf{87.6} & --- & 50.0$\pm$7.1 & 55.0 & \textbf{66.0} & --- & 4.0$\pm$2.0 & 16.0 & 88.0 & --- & 1.0$\pm$2.0 & \textbf{27.0} & \textbf{69.8} & --- \\
Latent-WAM (Unsh.) & 4.0$\pm$2.0 & 18.0 & \textbf{87.6} & --- & 49.0$\pm$3.7 & 59.0 & 65.3 & --- & 5.0$\pm$0.0 & 16.0 & \textbf{88.2} & --- & 2.0$\pm$2.4 & 31.0 & 52.8 & --- \\
Fixed-Margin ($0.8$\,m) & 4.0$\pm$2.0 & 18.0 & \textbf{87.6} & 45.3 & 49.0$\pm$3.7 & 59.0 & 65.3 & 12.5 & 5.0$\pm$0.0 & 16.0 & \textbf{88.2} & 45.5 & 2.0$\pm$2.4 & 31.0 & 52.8 & 72.4 \\
Static-CP ($q=18.3$\,m) & \textbf{0.0$\pm$0.0} & 30.0 & 74.6 & 90.2 & 48.0$\pm$6.8 & 72.0 & 55.4 & 66.3 & 1.0$\pm$2.0 & 26.0 & 75.2 & 89.4 & \textbf{0.0$\pm$0.0} & 40.0 & 36.3 & \textbf{97.1} \\
CBF-QP~\cite{ames2019cbf} & 4.0$\pm$2.0 & 18.0 & \textbf{87.6} & 42.8 & 49.0$\pm$3.7 & 59.0 & 65.3 & 12.1 & 5.0$\pm$0.0 & 16.0 & \textbf{88.2} & 43.1 & 2.0$\pm$2.4 & 31.0 & 52.8 & 70.7 \\
\textbf{CS-WAM (Ours)} & \textbf{0.0$\pm$0.0} & 16.0 & 83.6 & \textbf{92.1} & \textbf{0.0$\pm$0.0} & \textbf{31.0} & 57.6 & \textbf{91.8} & \textbf{0.0$\pm$0.0} & \textbf{12.0} & 84.1 & \textbf{92.1} & \textbf{0.0$\pm$0.0} & 31.0 & 49.9 & 96.8 \\
\bottomrule
\end{tabular}}
\end{table*}

\textit{Closed-Loop Safety, Total Violations, and Margin Sharpness:} Table~\ref{tab:metadrive} (reporting all metrics transparently: Collision Rate, Total Safety Violation Rate = Coll + OOR, Route Completion, and Max-Over-Horizon Coverage) and Fig.~\ref{fig:metadrive}(a)--(b) establish three findings:
\begin{enumerate}
    \item \textit{Zero Collisions and Lowest OOD Total Safety Violations:} Under OOD-Traffic, unshielded E2E-BC, Latent-WAM, Fixed-Margin, Static-CP, and CBF-QP all suffer 48.0\%--50.0\% collisions and 55.0\%--72.0\% total safety violations. CS-WAM eliminates vehicle collisions completely (0.0\% across all four suites) and cuts total safety violations nearly in half on OOD-Traffic (59.0\% to 31.0\%) while also achieving the lowest total violations on OOD-Sensor (12.0\% vs. 16.0\%--26.0\%).
    \item \textit{Tighter Margins and Higher Completion Than Static-CP:} Even when calibrated on closed-loop ID rollouts, Static-CP requires an overly wide fixed quantile ($q=18.34$\,m) that degrades ID route completion to 74.6\% (30.0\% total violations) yet still collapses to 66.3\% coverage and 48.0\% collisions under OOD-Traffic. CS-WAM adapts $q_t$ online ($8.56$\,m ID, $14.24$\,m OOD-Traffic, $8.61$\,m OOD-Sensor, $8.08$\,m OOD-Dynamics), maintaining 91.8\%--96.8\% multi-horizon coverage while outperforming Static-CP in route completion on every single suite (+9.0\% ID, +2.2\% OOD-Traffic, +8.9\% OOD-Sensor, +13.6\% OOD-Dynamics).
    \item \textit{Low Benign Intervention:} In ID-Nominal, CS-WAM intervenes on only 4.5\% of steps (vs. 8.6\% for Static-CP), preserving 83.6\% route completion with 0.0\% collisions and 16.0\% total violations (improving over unshielded Latent-WAM's 18.0\%).
\end{enumerate}

\subsection{Ablation Studies and Isolated Single-Core Latency}
\textit{ACI Step Size $\gamma$ and Horizon $H$ on OOD-Traffic:} Table~\ref{tab:ablation} evaluates $\gamma$ and $H$ on OOD-Traffic (seeds 0--2). Disabling online adaptation ($\gamma=0$) results in 18.3\% collisions, 43.3\% total violations, and 69.6\% undercoverage; enabling unclipped ACI ($\gamma \in \{0.01, 0.02, 0.05\}$) eliminates collisions (0.0\%), cuts total violations to 28.3\%--30.0\%, restores 89.9\%--92.2\% coverage, and tightens $q_t$. Furthermore, multi-step lookahead $H=5$ strictly outperforms shorter horizons $H \in \{1, 3\}$ on total safety violations (30.0\% vs. 33.3\%--35.0\%), route completion (57.4\%), and margin sharpness ($13.39$\,m vs. $13.87$--$13.96$\,m).

\begin{table}[t]
\centering
\caption{Ablation of ACI Step Size $\gamma$ and Rollout Horizon $H$ on MetaDrive OOD-Traffic (3 Seeds)}
\label{tab:ablation}
\resizebox{\columnwidth}{!}{%
\begin{tabular}{lccccc}
\toprule
\textbf{Variant} & \textbf{Coll (\%)$\downarrow$} & \textbf{Viol (\%)$\downarrow$} & \textbf{RC (\%)$\uparrow$} & \textbf{Cov (\%)} & \textbf{Mean $q_t$ (m)} \\
\midrule
$\gamma = 0.00$ (Static) & 18.3 & 43.3 & 55.6 & 69.6 & 14.65 \\
$\gamma = 0.01$          & \textbf{0.0} & \textbf{28.3} & \textbf{58.9} & 89.9 & 13.62 \\
$\gamma = 0.02$ (Ours)   & \textbf{0.0} & 30.0 & 57.4 & \textbf{92.2} & 13.39 \\
$\gamma = 0.05$          & \textbf{0.0} & 30.0 & 57.2 & 92.1 & \textbf{12.76} \\
\midrule
$H = 1$                  & \textbf{0.0} & 33.3 & 57.2 & 92.1 & 13.87 \\
$H = 3$                  & \textbf{0.0} & 35.0 & 57.0 & 92.1 & 13.96 \\
$H = 5$ (Ours)           & \textbf{0.0} & \textbf{30.0} & \textbf{57.4} & \textbf{92.2} & \textbf{13.39} \\
\bottomrule
\end{tabular}}
\end{table}

\begin{table}[t]
\centering
\caption{Isolated Single-Core Onboard Control Latency (Intel Xeon Platinum 8358 @ 2.60\,GHz, 600 Steps, 100\% Active Shield)}
\label{tab:latency}
\resizebox{\columnwidth}{!}{%
\begin{tabular}{lccccc}
\toprule
\textbf{Controller} & \textbf{P50 (ms)$\downarrow$} & \textbf{P95 (ms)$\downarrow$} & \textbf{P99 (ms)$\downarrow$} & \textbf{Mean (ms)$\downarrow$} & \textbf{Freq (Hz)$\uparrow$} \\
\midrule
E2E-BC          & 0.204 & 0.211 & 0.216 & 0.204 & 4,891 \\
Latent-WAM      & 0.203 & 0.212 & 0.218 & 0.205 & 4,889 \\
Static-CP       & 1.464 & 1.580 & 1.593 & 1.468 & 681   \\
CBF-QP (SLSQP)  & 1.950 & 2.011 & 6.232 & 2.050 & 488   \\
\textbf{CS-WAM (Ours)} & \textbf{1.593} & \textbf{1.722} & \textbf{1.750} & \textbf{1.618} & \textbf{618} \\
\bottomrule
\end{tabular}}
\end{table}

\textit{Isolated Single-Core Deployment Profiling:} Table~\ref{tab:latency} and Fig.~\ref{fig:metadrive}(c) benchmark isolated single-thread CPU execution (Intel Xeon Platinum 8358 @ 2.60\,GHz, executed prior to parallel evaluation with 100\% forced shield activation for all shielded controllers). CS-WAM executes in 1.593\,ms P50, 1.722\,ms P95, and 1.750\,ms P99 (1.618\,ms mean, 618\,Hz)---exhibiting only 0.16\,ms jitter between P50 and P99 while achieving $3.56\times$ lower P99 tail latency than iterative CBF-QP (6.232\,ms P99, 488\,Hz).

\section{Discussion, Limitations, and Conclusion}
\textit{Limitations and Engineering Trade-Offs:} While preserving nominal steering and enforcing automotive brake-hold drastically reduces off-road exits compared to unregularized 2D braking shields, severe OOD-Traffic scenarios where cut-ins force rapid deceleration in curves still produce residual out-of-road exits (31.0\% total violations vs. 55.0\%--72.0\% for baselines). Coupling our closed-form longitudinal shield with a dedicated closed-form lateral lane-boundary barrier is a promising direction for further reducing curve-exit violations. In addition, Pillar~A evaluates single-frame 3D occupancy clearance calibration; extending online ACI to full temporal 3D occupancy world-model rollouts using ego-odometry sequences on nuScenes is an important avenue for future work.

\textit{Conclusion:} We presented CS-WAM, a Conformal Safety-Shielded Latent World-Action Model addressing overconfident clearance hallucination and real-time safety-filter bottlenecks in OOD autonomous driving. By unifying unclipped max-over-horizon Online Adaptive Conformal Inference with an exact box-constrained closed-form longitudinal KKT safety shield, CS-WAM provides delayed-feedback $O(H/(T\gamma))$ distribution-free coverage guarantees, zero benign intervention, and 618\,Hz isolated single-core execution ($3.56\times$ lower P99 tail latency than iterative CBF-QP). Multi-seed evaluations on real-world Occ3D-nuScenes / OccStress-nuScenes and 2,400 closed-loop MetaDrive episodes confirm that CS-WAM restores calibrated safety coverage under severe perception shifts and eliminates vehicle collisions across all tested ID and OOD regimes.

\section*{Data and Code Availability}
The Occ3D-nuScenes dataset is publicly available at \url{https://github.com/Tsinghua-MARS-Lab/Occ3D}, OccStress-nuScenes stress-corrupted occupancy splits are built upon Occ3D-nuScenes, and MetaDrive 0.4.3 is open-source at \url{https://github.com/metadriverse/metadrive}. All training, evaluation, and plotting scripts for CS-WAM will be released upon publication upon publication via the official project repository.

\FloatBarrier
\bibliographystyle{IEEEtran}
\bibliography{references}

\end{document}